\documentclass[letterpaper,journal]{IEEEtran}

\usepackage{amsmath,amsfonts,amssymb}
\usepackage{algorithm}
\usepackage{algpseudocode}
\usepackage{array}
\usepackage[caption=false,font=normalsize,labelfont=sf,textfont=sf]{subfig}
\usepackage{textcomp}
\usepackage{stfloats}
\usepackage{url}
\usepackage{verbatim}
\usepackage{graphicx}
\usepackage{cite}
\usepackage{booktabs}
\usepackage{multirow}
\usepackage{xcolor}
\usepackage{float}
\usepackage{orcidlink}
\hypersetup{hidelinks}
\usepackage{cleveref}

\graphicspath{{figs/}{./}}
\definecolor{purple}{rgb}{0.65,0,0.65}
\newcommand{\rev}[1]{{\color{black}#1}}
\algnewcommand{\algorithmicinput}{\textbf{Input:}}
\algnewcommand{\algorithmicoutput}{\textbf{Output:}}
\algnewcommand{\Input}{\item[\algorithmicinput]}
\algnewcommand{\Output}{\item[\algorithmicoutput]}

\begin{document}

\title{Balanced Supervoxel Clustering for Large-Scale Urban Meshes}

\author{Qiaoyu Zhu~\orcidlink{0009-0000-4431-9927},
Guoqing Yang~\orcidlink{0000-0003-2012-3983}, and
Hui Huang*~\orcidlink{0000-0003-3212-0544},~\IEEEmembership{Fellow, IEEE}%
\thanks{*Corresponding author: Hui Huang.}%
\thanks{All authors are with the Guangdong Provincial Key Laboratory of Visual Media and Multidimensional Intelligence, College of Computer Science and Software Engineering, Shenzhen University, China. E-mail: qiaoyuzhu.stu@gmail.com, yangguoqing@szu.edu.cn, hhzhiyan@gmail.com.}}

\maketitle

\begin{abstract}
We present a balanced supervoxel clustering framework for large-scale urban meshes. Our method operates directly on mesh faces and combines mesh-aware feature learning with differentiable region partitioning. \rev{Under a target region budget, the partitioning loop alternates geometry-aware soft face assignments with updates of feature, spatial, and normal region representatives, while face adjacency supports feature propagation and regularizes assignments during training.} After hard assignment, a lightweight connectivity enforcement step removes most residual disconnected components. \rev{Experiments on SUM and Wuhan show balanced semantic alignment, boundary preservation, and geometric regularity, with the highest ASA, GR, and Boundary F1 across all target budgets in the reported face-based evaluation. EV is highest at all seven budgets on Wuhan and six of seven on SUM. In downstream tests, pooling predictions from a fixed face classifier within our supervoxels yields the highest mIoU and overall accuracy on both datasets.}
\end{abstract}


\begin{figure*}[!t]
  \centering
  \includegraphics[
    width=\linewidth,
    alt={Comparison of supervoxel clustering methods on a large-scale urban mesh, showing the input mesh, results of existing methods, and our boundary-aware and topology-consistent clustering result.}]{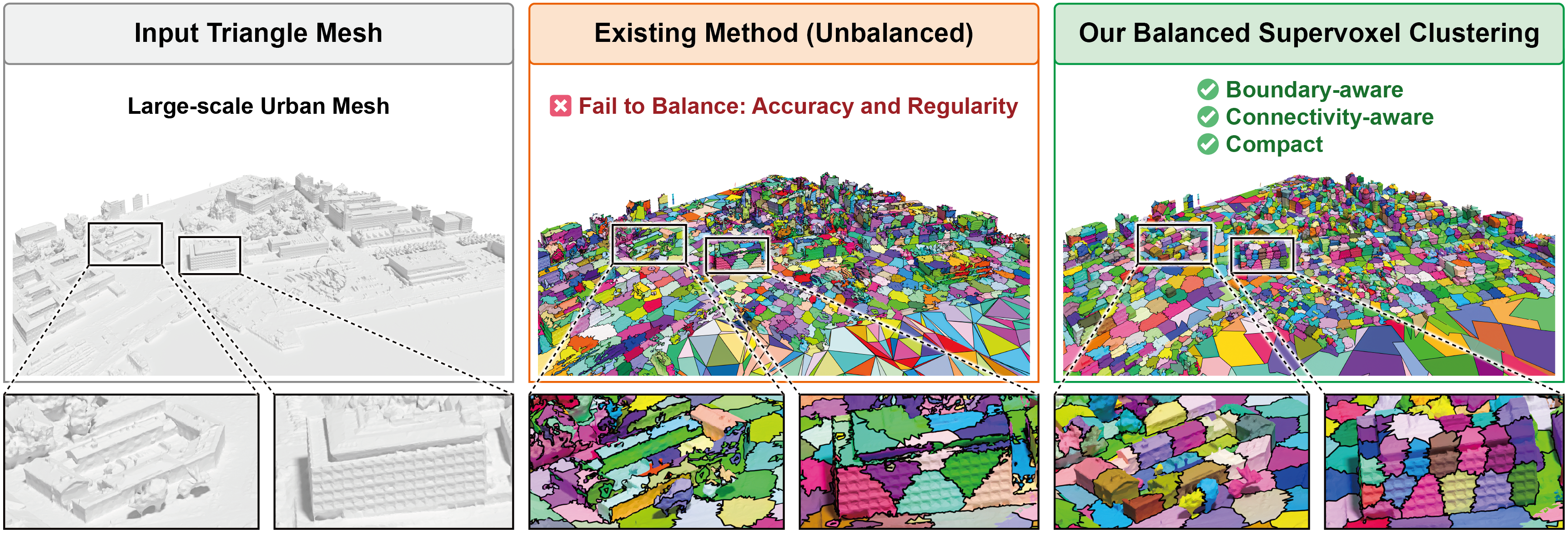}
  \caption{Balanced supervoxel clustering on a large-scale urban mesh. Given an input urban mesh (left), existing supervoxel methods often exhibit a trade-off among semantic alignment, geometric regularity, and connectivity (middle). Our framework produces boundary-aware and compact supervoxels with improved connectivity through mesh-aware feature learning and differentiable clustering (right).}
  \label{fig:teaser}
\end{figure*}

\section{Introduction}

\IEEEPARstart{S}{upervoxel} clustering provides a compact intermediate representation of 3D scenes by grouping mesh or point-cloud primitives into structurally coherent regions~\cite{benshabat2017graph,lin2018toward,papon2013voxel}. Such representations are widely used as intermediate units for downstream segmentation and detection~\cite{hui2022learning,zhu2024spgroup3d}. They are particularly useful in large-scale urban processing, where reducing the number of geometric primitives can simplify subsequent analysis while preserving local structure~\cite{akhavi2025challenges}.

Constructing reliable supervoxel partitions on large-scale urban meshes, however, remains challenging. Urban meshes contain irregular triangulations, reconstruction noise, and sharp surface discontinuities~\cite{akhavi2025challenges,gao2021sum}, while their geometry spans complex roofs, facades, roads, vegetation, and other structures with substantially different local characteristics~\cite{gao2021sum,gao2025sumparts,hao2025mfsm}. A useful partition should preserve meaningful boundaries while maintaining compact and regular regions. These objectives are inherently competing: strong boundary adherence may produce fragmented regions, whereas excessive compactness can blur interfaces between neighboring structures~\cite{giraud2017evaluation}. Fig.~\ref{fig:teaser} illustrates the trade-off motivating our balanced design.

\rev{Existing methods offer different ways to form regions. Classical methods use handcrafted geometric and appearance affinities~\cite{papon2013voxel,lin2018toward,gao2017saliency}, while point-cloud and LiDAR networks learn semantically consistent superpoints~\cite{hui2021superpoint,hui2023efficient,lu2025spcnet}. MO-SEAL~\cite{adam2022moseal} learns face-to-superfacet associations through attention-guided hierarchical edge collapse, demonstrating that mesh partitioning itself can be optimized end to end. Urban mesh analysis also integrates over-segmentation with semantic classification~\cite{gao2023pssnet} or learns semantic representations on native surfaces~\cite{schreiber2024metnet}. For urban over-segmentation, the central design question is how learned similarity, surface geometry, and mesh coherence should jointly determine regions under a requested partition budget.}

\rev{Our key observation is that a region's feature and geometric representatives should be refined together with its face assignments. We therefore formulate urban mesh over-segmentation as differentiable iterative clustering under a target region budget. Each iteration computes soft face-to-region assignments from feature, spatial, and normal representatives, then updates these representatives using the same assignments. This coupling lets surface geometry guide every reassignment and allows semantic supervision to shape the learned features through the partitioning process.}

\rev{A lightweight mesh-convolutional encoder~\cite{hanocka2019meshcnn} first propagates geometric and appearance cues over the face-dual graph. The resulting embeddings enter the clustering loop, where semantic reconstruction trains the region assignments and compactness and surface regularization constrain their spatial and geometric behavior. Face adjacency additionally regularizes neighboring soft assignments. These steps couple learned face similarity, explicit geometric region updates, and local mesh-based assignment constraints.}

\rev{After discretization, connectivity refinement handles residual disconnected fragments on the same face-dual graph. The dominant component of each predicted region is retained, while residual components are reassigned to neighboring regions. This complements the training constraint: adjacency smoothness encourages local assignment agreement across shared edges, whereas inference-time refinement addresses fragmentation left by hard assignment.}

We evaluate partition quality using achievable segmentation accuracy (ASA)~\cite{liu2011entropy}, explained variation (EV)~\cite{moore2008superpixel}, a mesh-adapted geometric regularity measure (GR) inspired by~\cite{giraud2017evaluation}, and Boundary F1. \rev{Experiments on SUM and Wuhan show that the proposed formulation produces partitions with stronger semantic alignment and boundary preservation than the evaluated baselines, while maintaining regular regions and high appearance consistency. The resulting regions also improve semantic classification over independent face-wise predictions with the same fixed classifier.}
\section{Related Work}

Since the literature on 3D over-segmentation is broad, we focus on methods most relevant to supervoxel partitioning and the analysis and processing of large-scale urban meshes.

\subsection{Traditional Non-Learning Methods}

Traditional supervoxel methods construct locally coherent regions from handcrafted geometric and appearance cues. VCCS~\cite{papon2013voxel} clusters samples using position, color, and surface normals, saliency-guided seeding~\cite{gao2017saliency} allocates additional seeds around geometric discontinuities, and BPSS~\cite{lin2018toward} formulates supervoxel generation as a subset-selection problem with adaptive resolution to improve boundary preservation on non-uniform point clouds. Graph-based formulations instead partition local primitives according to designed geometric affinities~\cite{benshabat2017graph}. These methods remain useful geometric references because they require no training data and provide interpretable control over region formation, but their representations and similarity functions are fixed by handcrafted design.

Mesh-native over-segmentation, often described as superfacet generation, directly groups triangular faces according to surface connectivity. Simari et al.~\cite{simari2014superfacets} introduced an iterative superfacet algorithm designed to scale to large meshes while balancing boundary adherence and compactness. In urban scene analysis, Rouhani et al.~\cite{rouhani2017semantic} first partition textured meshes into superfacets and subsequently classify the resulting regions using geometric, photometric, and contextual information. Wu et al.~\cite{wu2023robust} use adaptive spatial partitioning to rapidly generate superfacets before feature-aware region fusion. These approaches demonstrate the value of reducing a mesh to connected surface regions before higher-level processing, but the over-segmentation stage remains based on handcrafted geometric criteria or non-differentiable preprocessing rather than being jointly adapted with learned semantic representations.

\subsection{Deep Learning-Based Methods}

Learning-based over-segmentation couples representation learning with region formation. SPNet~\cite{hui2021superpoint} learns soft point-to-superpoint associations using semantic label consistency and spatial compactness. SuperLiDAR~\cite{hui2023efficient} extends learned over-segmentation to large-scale LiDAR data by combining learned point embeddings with spatial relationships, while SPCNet~\cite{lu2025spcnet} uses serialized neighborhoods together with class-aware distinction and purity objectives to preserve semantic consistency during superpoint aggregation. Other approaches investigate unsupervised superpoint growing~\cite{zhang2023growsp}, cross-modal supervoxel clustering~\cite{chen2023pointdc}, learned graph partitioning~\cite{hui2022learning}, and token-based region representations~\cite{lu20253dlst}. Despite different grouping mechanisms, these methods operate primarily on point clouds or LiDAR data and therefore do not directly use shared mesh edges as the underlying surface connectivity for region formation.

\rev{MO-SEAL~\cite{adam2022moseal} forms superfacets through attention-guided hierarchical edge collapse on mesh graphs and learns soft face-to-superfacet association maps with segmentation-aware supervision. Our formulation uses an explicit assignment--representative update loop under a target region budget.}

\rev{Related urban mesh methods also study over-segmentation within semantic analysis pipelines. PSSNet~\cite{gao2023pssnet} performs planarity-sensible over-segmentation before graph-based semantic classification and examines over-segmentation quality. Surface Graph~\cite{yang2023surfacegraph} and UrbanSegNet~\cite{zi2024urbansegnet} learn spatial and topological representations directly from urban meshes, while METNet~\cite{schreiber2024metnet} targets semantic segmentation using surface connectivity and geodesic relationships. Recent studies also investigate multimodal geometric and appearance information~\cite{hao2025mfsm} and finer part-level urban-mesh understanding~\cite{gao2025sumparts}.}

\rev{For urban mesh over-segmentation, our focus is on learning the surface partition itself as an intermediate representation. We couple feature learning with iterative updates of face assignments and feature, spatial, and normal region representatives under a target budget. Surface geometry enters the assignment distance and training objectives, while face adjacency supports assignment regularization during training and connectivity refinement at inference.}
\begin{figure*}[t]
    \centering
    \includegraphics[width=\linewidth, alt={Pipeline of the proposed method, showing mesh-aware face encoding, iterative differentiable clustering with feature, spatial, and normal cues, training-only loss computation, hard assignment, and inference-only connectivity enforcement.}]{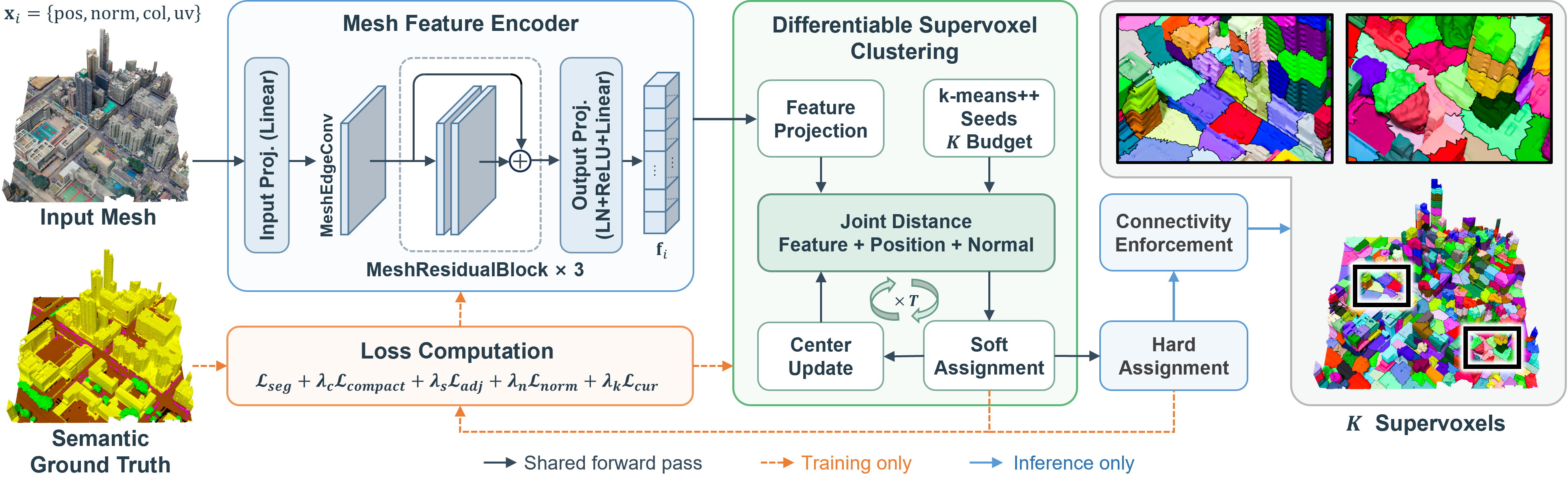}
    \caption{Overview of the proposed framework. A mesh-aware encoder extracts face-level representations over mesh adjacency, which are iteratively grouped into $K$ supervoxels through feature, spatial, and normal similarity. During training, semantic and geometric objectives optimize the clustering outputs, while at inference, hard assignments are followed by connectivity enforcement to reduce residual fragmentation.}
    \label{fig:framework}
\end{figure*}

\section{Method}
\label{sec:method}

\subsection{Overview}

Our design couples learned face-to-region assignments with explicit geometric region representatives, allowing surface geometry to guide region formation throughout differentiable clustering. Given a triangular mesh $\mathcal{M}$ with $N$ faces and a target budget $K$, we predict a face-level partition $\mathbf{z}\in\{1,\ldots,K\}^{N}$. As illustrated in Fig.~\ref{fig:framework}, an encoder aggregates geometric and appearance attributes over the face-dual graph and projects the resulting embeddings into the clustering space. Starting from $K$ seeds, the clustering loop alternates between soft assignment and updates of the feature, spatial, and normal representatives. Semantic reconstruction and geometric regularizers shape the partition during training, with adjacency regularization promoting local assignment agreement. At inference, hard assignments are followed by connectivity enforcement on the same graph to reduce residual fragments.

Training losses are evaluated on the differentiable-clustering partition, whereas connectivity enforcement is applied only after hard assignment during inference, as summarized in the complete workflow of Algorithm~\ref{alg:procedure}.

\begin{algorithm}[t]
\caption{Training and inference workflow}
\label{alg:procedure}
\begin{algorithmic}[1]
\Input Mesh $\mathcal{M}$, target budget $K$, clustering iterations $T$
\Output Updated model parameters in training mode; final face labels $\mathbf{z}$ in inference mode
\State Construct the face-dual graph $\mathcal{G}_f$
\State Encode faces: $\mathbf{s}\gets\psi(E_{\theta}(\mathcal{M},\mathcal{G}_f))$
\State Sample $K$ seeds by $k$-means++ in face-centroid space
\State Initialize $(\boldsymbol{\mu},\mathbf{g},\bar{\mathbf n})$ from the seeded faces
\For{$t=0,\ldots,T-1$}
    \State Compute temperature $\tau_t$ by linear annealing
    \State Compute distances $d_{ij}$ and soft assignments $A$
    \State Update $(\boldsymbol{\mu},\mathbf{g},\bar{\mathbf n})$ by assignment-weighted averaging
\EndFor
\State Obtain hard assignments $z_i\gets\arg\max_j A_{ij}$
\If{training}
    \State Compute $\mathcal{L}_{\mathrm{seg}}$ and $\mathcal{L}_{\mathrm{adj}}$ from soft assignments $A$
    \State Compute $\mathcal{L}_{\mathrm{compact}}$, $\mathcal{L}_{\mathrm{norm}}$, and $\mathcal{L}_{\mathrm{cur}}$ from $\mathbf{z}$ and soft-derived cluster representatives
    \State Update network and compactness parameters
\Else
    \State Apply connectivity enforcement to $\mathbf{z}$
    \State \Return $\mathbf{z}$
\EndIf
\end{algorithmic}
\end{algorithm}

\subsection{Mesh-Aware Face Encoding}
\label{sec:feature}

We represent the triangular mesh by its face-dual graph $\mathcal{G}_f=(\mathcal{F},\mathcal{E}_f)$, where $\mathcal{F}=\{1,\ldots,N\}$ denotes the mesh faces and $(u,v)\in\mathcal{E}_f$ if faces $u$ and $v$ share a mesh edge. For each face $i$, we concatenate geometric and appearance attributes:
\begin{equation}
\mathbf{x}_i =
[
\,\mathbf{p}^{\mathrm{enc}}_i
\|
\mathbf{n}_i
\|
\mathbf{c}_i
\|
\mathbf{u}_i
\,],
\label{eq:face_input}
\end{equation}
where $\mathbf n_i\in\mathbb{R}^3$ is the unit face normal, $\mathbf c_i\in\mathbb{R}^3$ is the RGB color, and $\mathbf u_i\in\mathbb{R}^2$ is the mean texture coordinate. For the mesh encoder, each face centroid is normalized as
\begin{equation}
\mathbf{p}^{\mathrm{enc}}_i
=
\frac{\mathbf{p}_i-\bar{\mathbf{p}}}{r},
\qquad
r=\max_i\|\mathbf{p}_i-\bar{\mathbf{p}}\|_2,
\end{equation}
where $\mathbf{p}_i$ is the face centroid in the native mesh coordinate system and $\bar{\mathbf p}$ is the mean face centroid. Training requires both valid texture coordinates and texture-derived RGB features for every face. During inference, unavailable color and texture-coordinate features may be zero-padded. The concatenated input is standardized feature-wise. We retain the original centroid $\mathbf p_i$ for clustering and geometric losses.

A lightweight MeshCNN-style encoder~\cite{hanocka2019meshcnn} propagates these attributes over adjacent mesh faces. Each graph convolution forms messages from neighboring face features and aggregates incoming messages at the target face. Let $E_{\theta}$ denote the encoder. The resulting face embedding is
\begin{equation}
\mathbf{f}_i
=
E_{\theta}(\mathbf{x},\mathcal{G}_f)_i.
\label{eq:mesh_embedding}
\end{equation}
The encoder preserves the original mesh resolution by omitting pooling, yielding one embedding per input face.

The two-layer projection $\psi$ maps each face embedding to a $D_c$-dimensional clustering feature,
\begin{equation}
\mathbf{s}_i=\psi(\mathbf{f}_i)\in\mathbb{R}^{D_c}.
\end{equation}
The encoder and clustering module are optimized jointly, allowing the partitioning objective to shape the learned face representation. Architecture and implementation details are given in Section~\ref{sec:Implementation_Details}.

\subsection{Differentiable Supervoxel Clustering}
\label{sec:clustering}

Given the face features $\{\mathbf{s}_i\}_{i=1}^{N}$, we construct $K$ supervoxels through iterative soft clustering. Each cluster $j$ is represented by a spatial center $\boldsymbol{\mu}_j\in\mathbb{R}^{3}$, a feature center $\mathbf{g}_j\in\mathbb{R}^{D_c}$, and a representative normal $\bar{\mathbf n}_j\in\mathbb{R}^{3}$. We first sample $K$ spatially distributed seed faces using $k$-means++~\cite{arthur2007kmeanspp} in the native face-centroid space and initialize the three cluster representatives from the corresponding seeded faces.

Geometry is used both to encode faces and to form regions. At every iteration, spatial and normal representatives contribute directly to the assignment distance; the resulting soft assignments then update all three representatives. Specifically, face $i$ is compared with cluster $j$ by
\begin{equation}
d_{ij}
=
\|\mathbf{s}_i-\mathbf{g}_j\|_2
+
\alpha
\|\mathbf{p}_i-\boldsymbol{\mu}_j\|_2
+
\beta
\|\mathbf{n}_i-\bar{\mathbf n}_j\|_2,
\label{eq:cluster_distance}
\end{equation}
where $\alpha$ is a learnable scalar controlling spatial compactness and $\beta$ is a fixed weight for normal similarity. The feature term allows the learned representation to guide region formation, while the spatial and normal terms maintain geometric locality.

We convert the distance into the following soft face-to-cluster assignment:
\begin{equation}
A_{ij}
=
\frac{
\exp(-d_{ij}/\tau_t)
}{
\sum_{k=1}^{K}\exp(-d_{ik}/\tau_t)
},
\qquad
\mathbf{a}_i=(A_{i1},\ldots,A_{iK}),
\label{eq:soft_assignment}
\end{equation}
where $\sum_j A_{ij}=1$ and $\tau_t$ controls the assignment sharpness. We linearly anneal the assignment temperature over successive clustering iterations:
\begin{equation}
\tau_t
=
\tau_{\mathrm{init}}
+
\frac{t}{T-1}
\left(
\tau_{\mathrm{min}}
-
\tau_{\mathrm{init}}
\right).
\label{eq:temperature}
\end{equation}
By default, we use $T=10$ clustering iterations with $\tau_{\mathrm{init}}=1.0$ and $\tau_{\mathrm{min}}=0.1$.

The same assignment matrix updates the three region representatives through weighted averaging, closing the loop between the current assignments and the feature--geometry description of each region:
\begin{equation}
\begin{aligned}
\boldsymbol{\mu}_j
&=
\frac{\sum_i A_{ij}\mathbf p_i}{q_j},
&
\mathbf g_j
&=
\frac{\sum_i A_{ij}\mathbf s_i}{q_j},
&
\bar{\mathbf n}_j
&=
\frac{\sum_i A_{ij}\mathbf n_i}{q_j},
\\[-1mm]
q_j
&=
\sum_i A_{ij}+\varepsilon.
\end{aligned}
\label{eq:center_update}
\end{equation}
Equations~\eqref{eq:cluster_distance}--\eqref{eq:center_update} are repeated for $T$ iterations. Because the assignment and center updates remain differentiable, the training objective can propagate through the clustering process to the feature encoder. After the final iteration, the corresponding hard partition is obtained as
\begin{equation}
z_i=\arg\max_j A_{ij}.
\label{eq:hard_assignment}
\end{equation}

\subsection{Training Objective}
\label{sec:objective}

We optimize the clustering stage using face-level semantic supervision together with regularizers for spatial localization, adjacency smoothness, and surface consistency.

Let $y_{ic}\in\{0,1\}$ denote the one-hot semantic label of face $i$ for class $c$. We first estimate the semantic distribution represented by cluster $j$ as
\begin{equation}
o_{jc}
=
\frac{
\sum_{i=1}^{N} A_{ij}y_{ic}
}{
\sum_{i=1}^{N} A_{ij}+\varepsilon
},
\label{eq:cluster_semantics}
\end{equation}
and reconstruct the face-level semantic prediction as
\begin{equation}
\hat y_{ic}
=
\sum_{j=1}^{K} A_{ij}o_{jc}.
\label{eq:semantic_reconstruction}
\end{equation}
The semantic reconstruction loss is
\begin{equation}
\mathcal{L}_{\mathrm{seg}}
=
-\frac{1}{N}
\sum_{i=1}^{N}
\sum_{c=1}^{C}
y_{ic}\log\hat y_{ic},
\label{eq:seg_loss}
\end{equation}
which favors supervoxels with consistent semantic content without introducing a separate semantic classifier.

We further regularize the geometry of the partition. Let $z_i=\arg\max_j A_{ij}$ denote the current hard assignment, while the cluster representatives are computed from the differentiable soft assignments. Spatial compactness is encouraged by
\begin{equation}
\mathcal{L}_{\mathrm{compact}}
=
\frac{1}{N}
\sum_{i=1}^{N}
\|
\mathbf p_i-\boldsymbol{\mu}_{z_i}
\|_2^2.
\label{eq:compact_loss}
\end{equation}
We regularize the soft assignment field over the face-dual graph to suppress abrupt assignment changes between adjacent faces of the input mesh:
\begin{equation}
\mathcal{L}_{\mathrm{adj}}
=
\frac{1}{|\mathcal E_f|}
\sum_{(u,v)\in\mathcal E_f}
\|
\mathbf a_u-\mathbf a_v
\|_2^2.
\label{eq:adj_loss}
\end{equation}
This term encourages local agreement but does not impose a hard connectivity constraint.

Normal and curvature regularizers jointly promote consistent local surface geometry:
\begin{align}
\mathcal{L}_{\mathrm{norm}}
&=
\frac{1}{N}
\sum_{i=1}^{N}
\|
\mathbf n_i-\bar{\mathbf n}_{z_i}
\|_2^2,
\label{eq:normal_loss}
\\
\mathcal{L}_{\mathrm{cur}}
&=
\frac{1}{N}
\sum_{i=1}^{N}
(
\kappa_i-\bar{\kappa}_{z_i}
)^2,
\label{eq:curvature_loss}
\end{align}
where $\kappa_i$ denotes the curvature associated with face $i$. The assignment-weighted cluster curvature is
\begin{equation}
\bar{\kappa}_j
=
\frac{
\sum_i A_{ij}\kappa_i
}{
\sum_i A_{ij}+\varepsilon
}.
\end{equation}

The complete training objective is
\begin{equation}
\mathcal{L}
=
\mathcal{L}_{\mathrm{seg}}
+
\lambda_c\mathcal{L}_{\mathrm{compact}}
+
\lambda_s\mathcal{L}_{\mathrm{adj}}
+
\lambda_n\mathcal{L}_{\mathrm{norm}}
+
\lambda_k\mathcal{L}_{\mathrm{cur}},
\label{eq:overall}
\end{equation}
where $\lambda_c$, $\lambda_s$, $\lambda_n$, and $\lambda_k$ control the relative contributions of the regularization terms. The corresponding weights are selected on the validation set and reported in Section~\ref{sec:Implementation_Details}.

\subsection{Connectivity Enforcement}
\label{sec:connectivity}

The adjacency regularizer in Eq.~(\ref{eq:adj_loss}) encourages locally coherent assignments during training, but it does not guarantee that every hard cluster forms a single connected component. We therefore apply a discrete connectivity enforcement step on the face-dual graph after hard assignment at inference.

For each predicted supervoxel label, we identify all connected components induced by faces carrying that label. The largest component retains the original label. Each remaining component is reassigned to the neighboring supervoxel with which it shares the largest number of face-adjacency edges. Because reassignment is performed only between adjacent regions, the procedure removes isolated fragments while preserving the local mesh structure.

Connectivity enforcement is parameter-free and is not involved in back-propagation. The training stage therefore uses adjacency-aware regularization to encourage coherent assignments, whereas the inference-time enforcement removes most residual disconnected components after discretization.

\section{Experiments}
\label{sec:experiments}

\subsection{Datasets and Experimental Setup}

\rev{We evaluate the proposed method on the SUM~\cite{gao2021sum} and Wuhan~\cite{yang2023surfacegraph} urban mesh datasets using their respective training, validation, and test splits. Both datasets provide large-scale urban meshes with face-level semantic annotations. Each mesh face is treated as one prediction and evaluation unit. Learning-based methods are trained on the training split, hyperparameters are selected on the validation split, and final results are reported on all 12 SUM and 22 Wuhan test scenes without test-scene adaptation.}

We evaluate target supervoxel budgets $K\in\{100,200,\ldots,700\}$, covering both coarse and fine partition granularities. All hyperparameters are selected on the validation set and fixed across all test scenes and budgets.

Unless otherwise stated, network parameters are fixed during evaluation. For our method, we repeat the clustering stage with five different $k$-means++ initialization seeds. For each initialization, the metrics are computed on all test scenes of the corresponding dataset and averaged across scenes, and we report the mean and standard deviation of these scene-averaged scores over the five clustering runs. This protocol measures sensitivity to clustering initialization for a fixed trained model.

\subsection{Evaluation Metrics}
\label{sec:metrics}

We evaluate partition quality using achievable segmentation accuracy (ASA)~\cite{liu2011entropy}, explained variation (EV)~\cite{moore2008superpixel}, a mesh-adapted geometric regularity measure (GR) inspired by~\cite{giraud2017evaluation}, and Boundary F1. These metrics characterize semantic alignment, appearance consistency, geometric regularity, and boundary preservation, respectively. Each metric is computed independently for each test scene, and the scene-level values are averaged with equal scene weight. Within each scene, ASA, EV, and GR are face-based, whereas boundary precision and recall are weighted by shared-edge length.

\textbf{Achievable Segmentation Accuracy.} ASA measures the maximum semantic agreement obtainable by assigning each supervoxel to its dominant ground-truth class. Let $K_a$ denote the actual number of non-empty output supervoxels:
\begin{equation}
\mathrm{ASA}
=
\frac{1}{N}
\sum_{k=1}^{K_a}
\max_g
|S_k\cap G_g|,
\end{equation}
where $S_k$ is the set of faces in supervoxel $k$ and $G_g$ denotes the faces of ground-truth class $g$.

\textbf{Explained Variation.} EV measures the fraction of appearance variation explained by the partition:
\begin{equation}
\mathrm{EV}
=
1-
\frac{
\sum_{k=1}^{K_a}
\sum_{i\in S_k}
\|\mathbf q_i-\bar{\mathbf q}_k\|_2^2
}{
\sum_{i=1}^{N}
\|\mathbf q_i-\bar{\mathbf q}\|_2^2
},
\end{equation}
where $\mathbf q_i$ is the RGB appearance vector of face $i$, $\bar{\mathbf q}_k$ is the mean appearance within $S_k$, and $\bar{\mathbf q}$ is the global mean.

\textbf{Geometric Regularity.} Following the regularity framework of Giraud et al.~\cite{giraud2017evaluation}, we define a mesh-adapted GR measure combining projected shape regularity with face-count balance at the supervoxel level:
\begin{equation}
\mathrm{GR}
=
\frac{1}{N}
\sum_{k=1}^{K_a}
|S_k|\,
\mathrm{SRC}_{\mathrm{mesh}}(S_k)\,
\mathrm{SBF}(S_k).
\end{equation}

The size-balance factor is defined directly from the number of mesh faces assigned to each supervoxel:
\begin{equation}
\mathrm{SBF}(S_k)
=
1-
\frac{\bigl||S_k|-\bar{S}\bigr|}
{\max\left(|S_k|,\bar{S}\right)},
\qquad
\bar{S}=\frac{N}{K_a}.
\end{equation}

Projected shape regularity is measured by
\begin{equation}
\begin{aligned}
\mathrm{SRC}_{\mathrm{mesh}}(S_k)
= \frac{1}{3}\bigg(
&1 + \sqrt{\frac{\lambda_{k,2}}{\lambda_{k,1}}} \\
&+ \min\left(
\frac{P_k^{\mathrm{hull}}}
     {P_k^{\mathrm{bdry}}+\epsilon},
1\right)
\bigg).
\end{aligned}
\end{equation}

Here, $\lambda_{k,1}\geq\lambda_{k,2}$ are the two largest eigenvalues of the face-centroid covariance after projection onto the dominant plane, $P_k^{\mathrm{hull}}$ denotes the convex-hull perimeter, and $P_k^{\mathrm{bdry}}$ is the supervoxel boundary length.

\begin{table*}[t]
    \centering
    \caption{Quantitative evaluation of supervoxel methods on the SUM and \rev{Wuhan test sets} for different target supervoxel budgets. Where shown, subscripts report the mean realized number of non-empty output supervoxels across the test scenes, rounded to the nearest integer. For Ours, entries report the mean $\pm$ standard deviation across five $k$-means++ seeds with fixed weights
    }
    \label{tab:metrics}
    \begingroup
    \scriptsize
    \setlength{\tabcolsep}{3.2pt}
    \renewcommand{\arraystretch}{1.0}
    \resizebox{\textwidth}{!}{%
        \begin{tabular}{l l *{7}{c}}
            \toprule
            Metric & Method & 100 & 200 & 300 & 400 & 500 & 600 & 700 \\

            \midrule

            \multicolumn{9}{l}{\textbf{SUM test set (12 scenes)}} \\

            \midrule

            \multirow{6}{*}{ASA$\uparrow$} & VCCS~\cite{papon2013voxel}
                & $0.7147_{90}$ & $0.7424_{184}$ & $0.7915_{313}$
                & $0.8090_{411}$ & $0.8225_{542}$ & $0.8249_{615}$ & $0.8367_{699}$ \\

            & VCCS-KNN~\cite{sha2020boundary}
                & $0.7115_{90}$ & $0.7556_{185}$ & $0.7944_{315}$
                & $0.8087_{411}$ & $0.8282_{542}$ & $0.8293_{620}$ & $0.8368_{705}$ \\

            & BPSS~\cite{lin2018toward}
                & $0.6792_{100}$ & $0.7332_{200}$ & $0.7621_{300}$
                & $0.7748_{400}$ & $0.7915_{500}$ & $0.8027_{600}$ & $0.8091_{700}$ \\

            & SPNet~\cite{hui2021superpoint}
                & $0.8083_{100}$ & $0.8571_{199}$ & $0.8773_{297}$
                & $0.8871_{393}$ & $0.8943_{488}$ & $0.8999_{582}$ & $0.9050_{677}$ \\

            & SPCNet~\cite{lu2025spcnet}
                & $0.8117_{96}$ & $0.8254_{185}$ & $0.8330_{267}$
                & $0.8395_{348}$ & $0.8431_{425}$ & $0.8461_{508}$ & $0.8501_{591}$ \\

            & Ours
                & $\mathbf{0.8463}\pm0.0013$ & $\mathbf{0.8831}\pm0.0027$ & $\mathbf{0.8987}\pm0.0018$
                & $\mathbf{0.9120}\pm0.0036$ & $\mathbf{0.9217}\pm0.0022$ & $\mathbf{0.9275}\pm0.0041$ & $\mathbf{0.9316}\pm0.0015$ \\

            \midrule

            \multirow{6}{*}{EV$\uparrow$} & VCCS~\cite{papon2013voxel}
                & $0.4682_{90}$ & $0.5413_{184}$ & $0.6254_{313}$
                & $0.6604_{411}$ & $0.6924_{542}$ & $0.6983_{615}$ & $0.7165_{699}$ \\

            & VCCS-KNN~\cite{sha2020boundary}
                & $0.4782_{90}$ & $0.5561_{185}$ & $0.6290_{315}$
                & $0.6606_{411}$ & $0.6934_{542}$ & $0.6967_{620}$ & $0.7146_{705}$ \\

            & BPSS~\cite{lin2018toward}
                & $0.4202_{100}$ & $0.5252_{200}$ & $0.5875_{300}$
                & $0.6129_{400}$ & $0.6476_{500}$ & $0.6655_{600}$ & $0.6804_{700}$ \\

            & SPNet~\cite{hui2021superpoint}
                & $0.6260_{100}$ & $0.7479_{199}$ & $\mathbf{0.7931}_{297}$
                & $0.8183_{393}$ & $0.8341_{488}$ & $0.8457_{582}$ & $0.8579_{677}$ \\

            & SPCNet~\cite{lu2025spcnet}
                & $0.5864_{96}$ & $0.6160_{185}$ & $0.6364_{267}$
                & $0.6524_{348}$ & $0.6619_{425}$ & $0.6688_{508}$ & $0.6787_{591}$ \\

            & Ours
                & $\mathbf{0.6659}\pm0.0040$ & $\mathbf{0.7558}\pm0.0031$ & $0.7917\pm0.0014$
                & $\mathbf{0.8201}\pm0.0046$ & $\mathbf{0.8390}\pm0.0028$ & $\mathbf{0.8513}\pm0.0037$ & $\mathbf{0.8594}\pm0.0019$ \\

            \midrule

            \multirow{6}{*}{GR$\uparrow$} & VCCS~\cite{papon2013voxel}
                & $0.4675_{90}$ & $0.4377_{184}$ & $0.4785_{313}$
                & $0.4877_{411}$ & $0.4802_{542}$ & $0.4767_{615}$ & $0.4853_{699}$ \\

            & VCCS-KNN~\cite{sha2020boundary}
                & $0.4737_{90}$ & $0.4517_{185}$ & $0.4776_{315}$
                & $0.4892_{411}$ & $0.4849_{542}$ & $0.4851_{620}$ & $0.4858_{705}$ \\

            & BPSS~\cite{lin2018toward}
                & $0.4906_{100}$ & $0.5203_{200}$ & $0.5633_{300}$
                & $0.5626_{400}$ & $0.5553_{500}$ & $0.5660_{600}$ & $0.5822_{700}$ \\

            & SPNet~\cite{hui2021superpoint}
                & $0.3422_{100}$ & $0.3230_{199}$ & $0.3211_{297}$
                & $0.3240_{393}$ & $0.3288_{488}$ & $0.3333_{582}$ & $0.3384_{677}$ \\

            & SPCNet~\cite{lu2025spcnet}
                & $0.3412_{96}$ & $0.3515_{185}$ & $0.3563_{267}$
                & $0.3714_{348}$ & $0.3760_{425}$ & $0.3847_{508}$ & $0.3876_{591}$ \\

            & Ours
                & $\mathbf{0.5735}\pm0.0026$ & $\mathbf{0.5763}\pm0.0017$ & $\mathbf{0.5821}\pm0.0043$
                & $\mathbf{0.5849}\pm0.0024$ & $\mathbf{0.5870}\pm0.0039$ & $\mathbf{0.5901}\pm0.0012$ & $\mathbf{0.5868}\pm0.0033$ \\

            \midrule

            \multirow{6}{*}{Boundary F1$\uparrow$} & VCCS~\cite{papon2013voxel}
                & $0.4154_{90}$ & $0.4103_{184}$ & $0.4014_{313}$
                & $0.4004_{411}$ & $0.4043_{542}$ & $0.4047_{615}$ & $0.4140_{699}$ \\

            & VCCS-KNN~\cite{sha2020boundary}
                & $0.4232_{90}$ & $0.4122_{185}$ & $0.4065_{315}$
                & $0.4053_{411}$ & $0.4041_{542}$ & $0.4021_{620}$ & $0.4118_{705}$ \\

            & BPSS~\cite{lin2018toward}
                & $0.2390_{100}$ & $0.2846_{200}$ & $0.2866_{300}$
                & $0.3081_{400}$ & $0.3270_{500}$ & $0.3317_{600}$ & $0.3424_{700}$ \\

            & SPNet~\cite{hui2021superpoint}
                & $0.2393_{100}$ & $0.2645_{199}$ & $0.2680_{297}$
                & $0.2641_{393}$ & $0.2546_{488}$ & $0.2442_{582}$ & $0.2364_{677}$ \\

            & SPCNet~\cite{lu2025spcnet}
                & $0.2817_{96}$ & $0.2800_{185}$ & $0.2794_{267}$
                & $0.2782_{348}$ & $0.2779_{425}$ & $0.2777_{508}$ & $0.2776_{591}$ \\

            & Ours
                & $\mathbf{0.5289}\pm0.0010$ & $\mathbf{0.5387}\pm0.0025$ & $\mathbf{0.5209}\pm0.0011$
                & $\mathbf{0.5171}\pm0.0034$ & $\mathbf{0.5134}\pm0.0048$ & $\mathbf{0.5076}\pm0.0020$ & $\mathbf{0.5006}\pm0.0040$ \\

            \midrule

            \multicolumn{9}{l}{\rev{\textbf{Wuhan test set (22 scenes)}}} \\

            \midrule

            \multirow{6}{*}{\rev{ASA$\uparrow$}} & \rev{VCCS~\cite{papon2013voxel}}
                & \rev{$0.7401_{101}$} & \rev{$0.7568_{200}$} & \rev{$0.7657_{299}$}
                & \rev{$0.7693_{399}$} & \rev{$0.7693_{502}$} & \rev{$0.7657_{603}$} & \rev{$0.7583_{702}$} \\

            & \rev{VCCS-KNN~\cite{sha2020boundary}}
                & \rev{$0.7427_{101}$} & \rev{$0.7636_{201}$} & \rev{$0.7778_{300}$}
                & \rev{$0.7857_{400}$} & \rev{$0.7931_{501}$} & \rev{$0.7998_{603}$} & \rev{$0.8034_{702}$} \\

            & \rev{BPSS~\cite{lin2018toward}}
                & \rev{$0.7060_{100}$} & \rev{$0.7502_{200}$} & \rev{$0.7661_{300}$}
                & \rev{$0.7764_{400}$} & \rev{$0.7844_{500}$} & \rev{$0.7915_{600}$} & \rev{$0.7976_{700}$} \\

            & \rev{SPNet~\cite{hui2021superpoint}}
                & \rev{$0.7399_{100}$} & \rev{$0.7714_{200}$} & \rev{$0.7853_{300}$}
                & \rev{$0.7949_{400}$} & \rev{$0.8034_{500}$} & \rev{$0.8109_{600}$} & \rev{$0.8170_{700}$} \\

            & \rev{SPCNet~\cite{lu2025spcnet}}
                & \rev{$0.7389_{95}$} & \rev{$0.7584_{187}$} & \rev{$0.7677_{277}$}
                & \rev{$0.7754_{366}$} & \rev{$0.7812_{451}$} & \rev{$0.7848_{538}$} & \rev{$0.7890_{619}$} \\

            & \rev{Ours}
                & \rev{$\mathbf{0.8171}\pm0.0006$} & \rev{$\mathbf{0.8459}\pm0.0004$} & \rev{$\mathbf{0.8608}\pm0.0005$}
                & \rev{$\mathbf{0.8710}\pm0.0005$} & \rev{$\mathbf{0.8793}\pm0.0003$} & \rev{$\mathbf{0.8857}\pm0.0008$} & \rev{$\mathbf{0.8908}\pm0.0005$} \\

            \midrule

            \multirow{6}{*}{\rev{EV$\uparrow$}} & \rev{VCCS~\cite{papon2013voxel}}
                & \rev{$0.3064_{101}$} & \rev{$0.3465_{200}$} & \rev{$0.3722_{299}$}
                & \rev{$0.3817_{399}$} & \rev{$0.3868_{502}$} & \rev{$0.3851_{603}$} & \rev{$0.3775_{702}$} \\

            & \rev{VCCS-KNN~\cite{sha2020boundary}}
                & \rev{$0.3129_{101}$} & \rev{$0.3561_{201}$} & \rev{$0.3832_{300}$}
                & \rev{$0.4017_{400}$} & \rev{$0.4149_{501}$} & \rev{$0.4271_{603}$} & \rev{$0.4361_{702}$} \\

            & \rev{BPSS~\cite{lin2018toward}}
                & \rev{$0.2910_{100}$} & \rev{$0.3574_{200}$} & \rev{$0.3852_{300}$}
                & \rev{$0.4039_{400}$} & \rev{$0.4184_{500}$} & \rev{$0.4313_{600}$} & \rev{$0.4409_{700}$} \\

            & \rev{SPNet~\cite{hui2021superpoint}}
                & \rev{$0.3463_{100}$} & \rev{$0.3976_{200}$} & \rev{$0.4251_{300}$}
                & \rev{$0.4460_{400}$} & \rev{$0.4637_{500}$} & \rev{$0.4776_{600}$} & \rev{$0.4894_{700}$} \\

            & \rev{SPCNet~\cite{lu2025spcnet}}
                & \rev{$0.3245_{95}$} & \rev{$0.3586_{187}$} & \rev{$0.3823_{277}$}
                & \rev{$0.3973_{366}$} & \rev{$0.4103_{451}$} & \rev{$0.4198_{538}$} & \rev{$0.4284_{619}$} \\

            & \rev{Ours}
                & \rev{$\mathbf{0.6968}\pm0.0014$} & \rev{$\mathbf{0.7497}\pm0.0006$} & \rev{$\mathbf{0.7779}\pm0.0012$}
                & \rev{$\mathbf{0.7949}\pm0.0016$} & \rev{$\mathbf{0.8088}\pm0.0004$} & \rev{$\mathbf{0.8188}\pm0.0013$} & \rev{$\mathbf{0.8265}\pm0.0013$} \\

            \midrule

            \multirow{6}{*}{\rev{GR$\uparrow$}} & \rev{VCCS~\cite{papon2013voxel}}
                & \rev{$0.4042_{101}$} & \rev{$0.3998_{200}$} & \rev{$0.3936_{299}$}
                & \rev{$0.3853_{399}$} & \rev{$0.3704_{502}$} & \rev{$0.3537_{603}$} & \rev{$0.3322_{702}$} \\

            & \rev{VCCS-KNN~\cite{sha2020boundary}}
                & \rev{$0.4092_{101}$} & \rev{$0.4144_{201}$} & \rev{$0.4218_{300}$}
                & \rev{$0.4235_{400}$} & \rev{$0.4246_{501}$} & \rev{$0.4279_{603}$} & \rev{$0.4280_{702}$} \\

            & \rev{BPSS~\cite{lin2018toward}}
                & \rev{$0.4667_{100}$} & \rev{$0.4211_{200}$} & \rev{$0.4385_{300}$}
                & \rev{$0.4455_{400}$} & \rev{$0.4481_{500}$} & \rev{$0.4515_{600}$} & \rev{$0.4518_{700}$} \\

            & \rev{SPNet~\cite{hui2021superpoint}}
                & \rev{$0.3571_{100}$} & \rev{$0.3692_{200}$} & \rev{$0.3719_{300}$}
                & \rev{$0.3751_{400}$} & \rev{$0.3772_{500}$} & \rev{$0.3764_{600}$} & \rev{$0.3761_{700}$} \\

            & \rev{SPCNet~\cite{lu2025spcnet}}
                & \rev{$0.3649_{95}$} & \rev{$0.3767_{187}$} & \rev{$0.3770_{277}$}
                & \rev{$0.3832_{366}$} & \rev{$0.3822_{451}$} & \rev{$0.3852_{538}$} & \rev{$0.3898_{619}$} \\

            & \rev{Ours}
                & \rev{$\mathbf{0.4853}\pm0.0047$} & \rev{$\mathbf{0.4782}\pm0.0028$} & \rev{$\mathbf{0.4771}\pm0.0031$}
                & \rev{$\mathbf{0.4756}\pm0.0008$} & \rev{$\mathbf{0.4748}\pm0.0009$} & \rev{$\mathbf{0.4744}\pm0.0020$} & \rev{$\mathbf{0.4745}\pm0.0014$} \\

            \midrule

             \multirow{6}{*}{\rev{Boundary F1$\uparrow$}} & \rev{VCCS~\cite{papon2013voxel}}
                & \rev{$0.3402_{101}$} & \rev{$0.3402_{200}$} & \rev{$0.3419_{299}$}
                & \rev{$0.3441_{399}$} & \rev{$0.3483_{502}$} & \rev{$0.3506_{603}$} & \rev{$0.3523_{702}$} \\

            & \rev{VCCS-KNN~\cite{sha2020boundary}}
                & \rev{$0.3429_{101}$} & \rev{$0.3442_{201}$} & \rev{$0.3455_{300}$}
                & \rev{$0.3465_{400}$} & \rev{$0.3473_{501}$} & \rev{$0.3478_{603}$} & \rev{$0.3488_{702}$} \\

            & \rev{BPSS~\cite{lin2018toward}}
                & \rev{$0.2241_{100}$} & \rev{$0.2328_{200}$} & \rev{$0.2365_{300}$}
                & \rev{$0.2384_{400}$} & \rev{$0.2399_{500}$} & \rev{$0.2417_{600}$} & \rev{$0.2428_{700}$} \\

            & \rev{SPNet~\cite{hui2021superpoint}}
                & \rev{$0.2863_{100}$} & \rev{$0.2882_{200}$} & \rev{$0.2911_{300}$}
                & \rev{$0.2925_{400}$} & \rev{$0.2942_{500}$} & \rev{$0.2959_{600}$} & \rev{$0.2971_{700}$} \\

            & \rev{SPCNet~\cite{lu2025spcnet}}
                & \rev{$0.2487_{95}$} & \rev{$0.2523_{187}$} & \rev{$0.2532_{277}$}
                & \rev{$0.2554_{366}$} & \rev{$0.2563_{451}$} & \rev{$0.2570_{538}$} & \rev{$0.2573_{619}$} \\

            & \rev{Ours}
                & \rev{$\mathbf{0.4136}\pm0.0024$} & \rev{$\mathbf{0.4376}\pm0.0010$} & \rev{$\mathbf{0.4436}\pm0.0006$}
                & \rev{$\mathbf{0.4455}\pm0.0011$} & \rev{$\mathbf{0.4458}\pm0.0013$} & \rev{$\mathbf{0.4450}\pm0.0012$} & \rev{$\mathbf{0.4438}\pm0.0005$} \\
            \bottomrule
        \end{tabular}%
    }
    \endgroup
\end{table*}

\textbf{Boundary F1.} Let $\mathcal E$ denote the adjacent face pairs of the mesh. Predicted and ground-truth boundary edges are
\begin{equation}
\begin{aligned}
\mathcal{B}_p
&= \{(u,v)\in\mathcal{E}\mid p_u\neq p_v\},\\
\mathcal{B}_g
&= \{(u,v)\in\mathcal{E}\mid g_u\neq g_v\},
\end{aligned}
\end{equation}
where $p_u$ and $g_u$ denote the predicted supervoxel label and ground-truth semantic label of face $u$, respectively.

For a boundary edge $e$, let $\mathbf c_e$ denote its midpoint and $w_e$ its physical length. With spatial tolerance $\epsilon$, we compute edge-length-weighted boundary precision and recall:
\begin{align}
P &=
\frac{
\sum\limits_{e\in\mathcal B_p}
w_e\,
\mathbf{1}
\left[
\min\limits_{e'\in\mathcal B_g}
\|\mathbf c_e-\mathbf c_{e'}\|_2
\leq\epsilon
\right]
}{
\sum\limits_{e\in\mathcal B_p}w_e
},
\\
R &=
\frac{
\sum\limits_{e\in\mathcal B_g}
w_e\,
\mathbf{1}
\left[
\min\limits_{e'\in\mathcal B_p}
\|\mathbf c_e-\mathbf c_{e'}\|_2
\leq\epsilon
\right]
}{
\sum\limits_{e\in\mathcal B_g}w_e
}.
\end{align}
The Boundary F1 score is defined as
\begin{equation}
\mathrm{Boundary~F1}
=
\frac{2PR}{P+R}.
\end{equation}

\rev{We use the same tolerance $\epsilon=0.01$ in each dataset's native coordinate system for every method. Supp. Section I defines the area-weighted ASA, EV, and GR variants used to assess sensitivity to tessellation density.}

\subsection{Implementation Details}
\label{sec:Implementation_Details}

The 64-D encoder uses one MeshEdgeConv layer followed by three residual blocks. A projection yields 128-D clustering features. The encoder uses normalized face centroids. Clustering distances, center updates, and geometric losses use face centroids in the native coordinate system of each mesh.

The encoder and clustering module are optimized end to end using Adam with a learning rate of $1\times10^{-3}$, a weight decay of $1\times10^{-4}$, and a batch size of $1$. Each forward pass performs $T=10$ clustering iterations. The assignment temperature decreases linearly from $1.0$ to $0.10$, and we select seeds using $k$-means++~\cite{arthur2007kmeanspp} in face-centroid space.

The semantic reconstruction loss has unit weight. The remaining weights are selected on the validation set by a log-space search over $\{10^{-6},10^{-5},10^{-4},10^{-3},10^{-2}\}$, yielding $\lambda_c=10^{-5}$, $\lambda_s=10^{-3}$, $\lambda_n=10^{-2}$, and $\lambda_k=10^{-3}$. The learnable spatial weight $\alpha$ is initialized to $7.5$, and the normal-distance weight is fixed to $\beta=0.10$. \rev{Sensitivity to $T$, the final assignment temperature, and $\beta$ is reported in Supp. Section II}. All experiments are conducted on a single NVIDIA RTX 4090 GPU with 24\,GB of memory.

\subsection{Baselines}

We compare with VCCS~\cite{papon2013voxel}, VCCS-KNN~\cite{sha2020boundary}, BPSS~\cite{lin2018toward}, SPNet~\cite{hui2021superpoint}, and SPCNet~\cite{lu2025spcnet}. VCCS, VCCS-KNN, and BPSS are unsupervised geometry-based baselines, whereas SPNet and SPCNet are supervised learning-based baselines.

Because SPNet and SPCNet are designed for point clouds, we represent each mesh face by a point at its centroid and transfer the corresponding face-level semantic annotation to that point during training. The predicted point-level superpoint label is then mapped back to the originating mesh face for evaluation. Both learned baselines use the same training, validation, and test split as our method. Thus, they are supervision-matched in their use of semantic annotations, although their input representation remains point-based rather than mesh-native. All methods are evaluated on the same test scenes using the face-level metrics defined in Section~\ref{sec:metrics}. This keeps the evaluation unit and test set consistent across all methods.

The column headings indicate the requested supervoxel budgets $K$. The realized number of non-empty output supervoxels may differ from $K$ for some methods. Where shown, the subscript in Table~\ref{tab:metrics} reports the mean realized partition size across the test scenes of the corresponding dataset, rounded to the nearest integer. The proposed method also uses $K$ as its target partition budget.

\subsection{Main Results}

\rev{\textbf{Overall comparison.} Our partitions achieve the highest ASA, GR, and Boundary F1 at every target budget on both datasets (Table~\ref{tab:metrics}). SPNet comes close to our EV on SUM and slightly exceeds it at one budget, yet its Boundary F1 is lower throughout. A region that spans two surfaces of similar color can still have low internal color variation even when it misses the semantic boundary between them.}

\rev{\textbf{Budget and initialization.} As the budget increases, our regions become more homogeneous in class and color on both datasets. Boundary F1 peaks earlier on SUM and levels off at finer budgets on Wuhan. On the Wuhan facade in Fig.~\ref{fig:qualitative_wuhan}, separating a window from the surrounding wall can improve both class purity and color homogeneity. A further split within the wall adds a predicted edge whose length counts against boundary precision wherever it falls outside the matching tolerance. The variation across clustering seeds is small relative to the change in ASA and EV from coarse to fine partitions.}

\begin{figure*}[p]
    \centering
    \includegraphics[
        width=\textwidth,
        alt={Qualitative comparison on three SUM test scenes arranged in columns, with rows showing the input mesh, semantic ground truth, VCCS, VCCS-KNN, BPSS, SPNet, SPCNet, and the proposed method.}
    ]{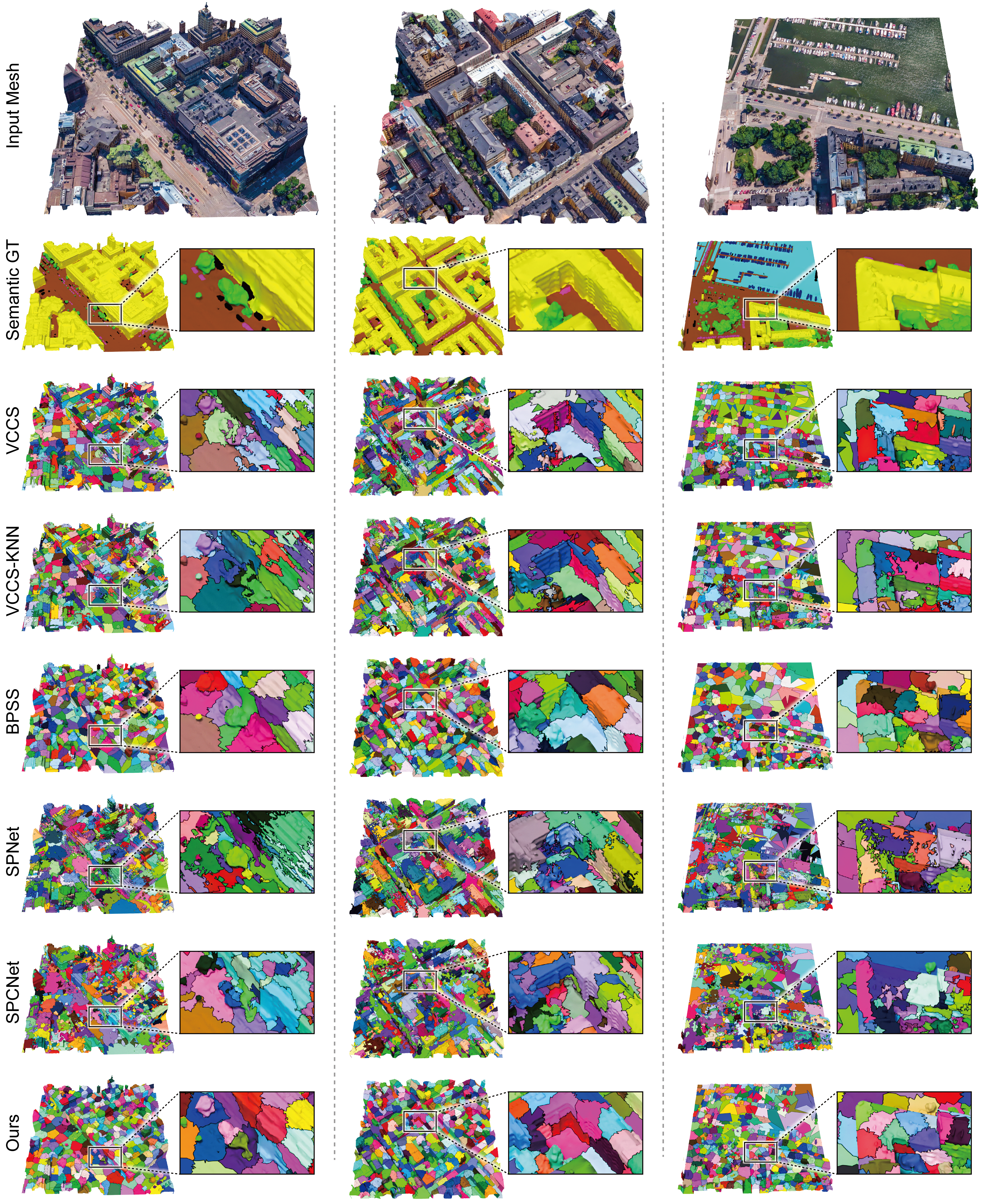}
    \caption{Qualitative comparison on three representative SUM test scenes at $K\approx500$. Rows show the input mesh, semantic ground truth, VCCS, VCCS-KNN, BPSS, SPNet, SPCNet, and Ours. Zoomed regions highlight challenging boundaries.}
    \label{fig:qualitative_sum}
\end{figure*}

\begin{figure*}[p]
    \centering
    \includegraphics[
        width=\textwidth,
        alt={Qualitative comparison on three Wuhan test scenes arranged in columns, with rows showing the input mesh, semantic ground truth, VCCS, VCCS-KNN, BPSS, SPNet, SPCNet, and the proposed method.}
    ]{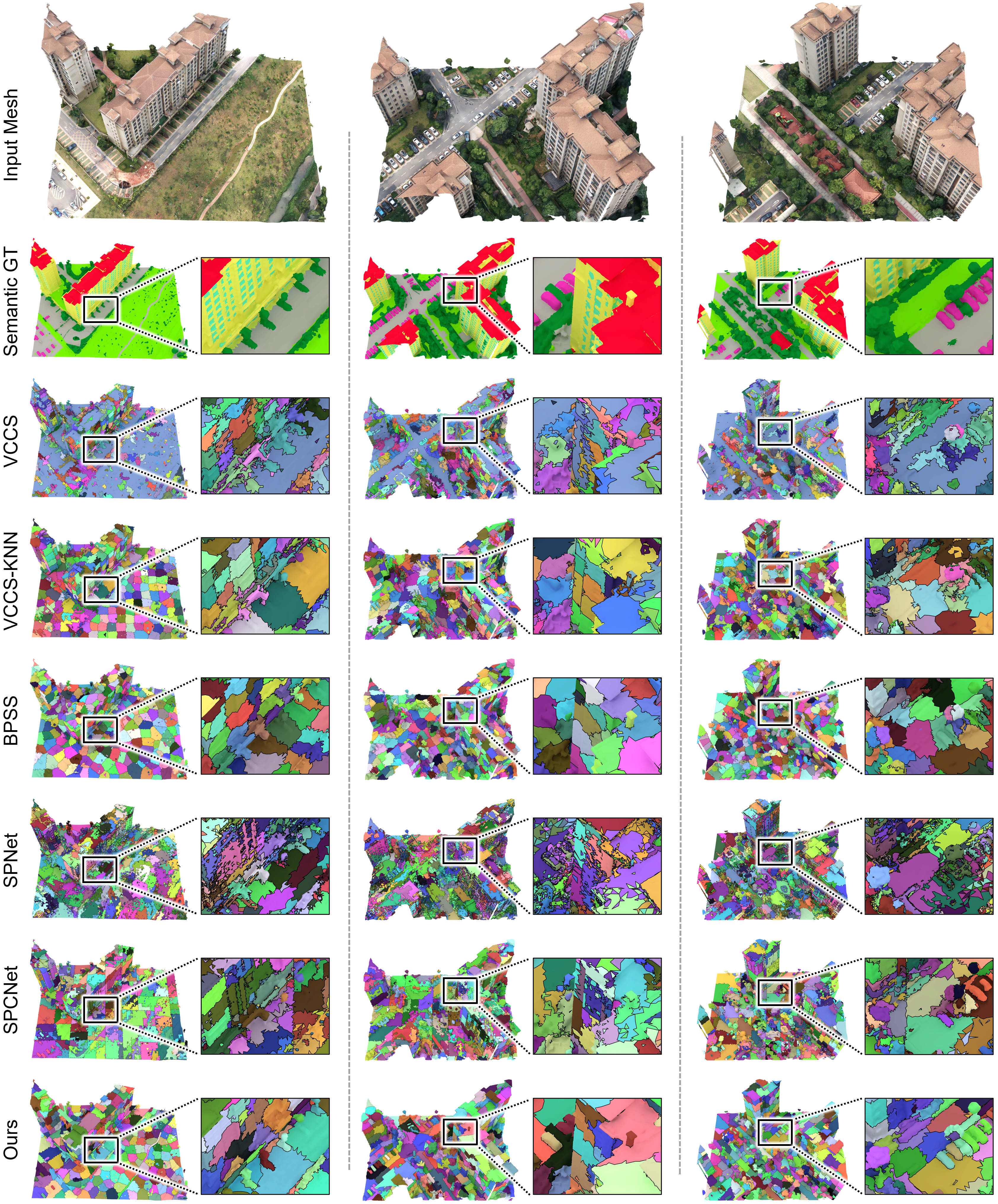}
    \caption{\rev{Qualitative comparison on three representative Wuhan test scenes at $K\approx500$. Rows show the input mesh, semantic ground truth, VCCS, VCCS-KNN, BPSS, SPNet, SPCNet, and Ours. Zoomed regions highlight challenging boundaries.}}
    \label{fig:qualitative_wuhan}
\end{figure*}

\rev{\textbf{Qualitative comparison.} In the middle SUM close-up (Fig.~\ref{fig:qualitative_sum}), several of our supervoxels cover a single roof, yet their outer edges follow the building corner. The left Wuhan close-up (Fig.~\ref{fig:qualitative_wuhan}) shows the trade-off at a finer scale. SPNet divides the facade into narrow strips. Our regions cover broader stretches of wall, but some span several windows. A partition can thus preserve the outline of a building while losing details within its facade. (Supp. Fig. 1 and Fig. 2 show further SUM and Wuhan scenes.)}

\subsection{Downstream Semantic Classification}
\label{sec:downstream}

\rev{\textbf{Evaluation protocol.} We train one random forest per dataset on color and geometric face features. Every partition receives the same face probabilities. At $K=700$, we average these probabilities within each supervoxel and assign its most probable class to its faces. Unassigned faces keep their original predictions. An isolated error can then be corrected by neighboring faces, while a region that crosses a semantic boundary must assign the same label to both sides. We report mean intersection over union (mIoU) and overall accuracy (OA) over all labeled test faces, with the mean and sample standard deviation across five partition seeds for our method (Supp. Section III).}

\begin{table}[t]
    \centering
    \caption{\rev{Downstream semantic classification using face-count-based evaluation at $K=700$}}
    \label{tab:downstream}
    \begingroup
    \scriptsize
    \setlength{\tabcolsep}{2.1pt}
    \renewcommand{\arraystretch}{1.02}
    \rev{%
        \begin{tabular}{l*{4}{c}}
            \toprule
            & \multicolumn{2}{c}{SUM} & \multicolumn{2}{c}{Wuhan} \\
            \cmidrule(lr){2-3}\cmidrule(lr){4-5}
            Partition & mIoU$\uparrow$ ($\%$) & OA$\uparrow$ ($\%$) & mIoU$\uparrow$ ($\%$) & OA$\uparrow$ ($\%$) \\
            \midrule
            None (face RF) & $50.14$ & $82.92$ & $47.61$ & $72.25$ \\
            VCCS & $45.69$ & $80.60$ & $41.61$ & $65.82$ \\
            VCCS-KNN & $46.90$ & $83.64$ & $40.60$ & $65.15$ \\
            BPSS & $43.25$ & $79.74$ & $39.10$ & $64.14$ \\
            SPNet & $57.23$ & $89.78$ & $43.46$ & $68.13$ \\
            SPCNet & $48.55$ & $83.46$ & $38.71$ & $63.90$ \\
            Ours & $\mathbf{61.21}\pm0.15$ & $\mathbf{91.30}\pm0.07$ & $\mathbf{52.24}\pm0.20$ & $\mathbf{72.50}\pm0.12$ \\
            \bottomrule
        \end{tabular}
    }%
    \endgroup
\end{table}

\rev{\textbf{Effect of region pooling.} Pooling with our partitions improves both scores over face-wise prediction on SUM and Wuhan (Table~\ref{tab:downstream}). On SUM, VCCS-KNN also raises OA, but its mIoU falls. It labels more faces correctly overall even as overlap decreases when each class receives equal weight. On Wuhan, our partitions improve mean class overlap with little change in OA, while every other partition lowers mIoU. With the face predictions fixed, these differences show how the choice of faces that share a label affects the classifier.}

\subsection{Efficiency and Scalability}

\textbf{Runtime breakdown.} At the coarsest budget, loading and preparing the SUM meshes take most of the evaluation time. Connectivity refinement is the next largest cost. Feature extraction and soft clustering together account for less than three percent of the total, so even a substantial speedup in the network would have little effect on the time to process a complete scene at this budget.

\textbf{Effect of the budget.} The geometry-based methods are fastest throughout Table~\ref{tab:runtime-per-mesh}. Among the learned methods, ours is fastest on all three meshes at coarse budgets, while SPNet and SPCNet are faster at the finest budget. Their runtimes change little as the budget grows. In our clustering loop, each face is compared with every region at each iteration, so requesting a finer partition increases the work even on exactly the same mesh.

\textbf{Memory scaling.} For a given mesh, peak GPU memory grows nearly in proportion to the budget. Doubling $K$ from 300 to 600 nearly doubles peak memory on all three meshes, while runtime increases by just over a third. Soft clustering stores one assignment per face--region pair. A denser mesh therefore leaves room for fewer regions under the same GPU memory limit, even though the encoder weights are fixed.

\begin{table}[t]
    \centering
    \caption{Runtime comparison and GPU memory scaling on three representative SUM test scenes with different mesh sizes. Each mesh is evaluated independently. All methods use the same hardware and timing protocol. GPU memory for our method is rounded to the nearest MiB}
    \label{tab:runtime-per-mesh}
    \scriptsize
    \setlength{\tabcolsep}{3.5pt}
    \resizebox{\columnwidth}{!}{%
    \begin{tabular}{@{}l c c c c c c c c@{}}
        \toprule
        \multirow{2}{*}{\shortstack{Mesh size\\(faces)}} &
        \multirow{2}{*}{Target $K$} &
        \multicolumn{6}{c}{Runtime (s)} &
        \multirow{2}{*}{\shortstack{Peak GPU memory \\(MiB) for our method}} \\
        \cmidrule(lr){3-8}
        & & VCCS & VCCS-KNN & BPSS & SPNet & SPCNet & Ours & \\
        \midrule

        \multirow{7}{*}{\shortstack{Small\\(163,795)}}
        & 100 & 0.82 & 0.99 & 0.94 & 10.05 & 9.39 & 8.31 & 658 \\
        & 200 & 1.04 & 0.80 & 0.99 & 10.31 & 9.47 & 9.01 & 1,284 \\
        & 300 & 1.03 & 0.95 & 0.98 & 9.98 & 9.88 & 9.70 & 1,905 \\
        & 400 & 1.13 & 0.97 & 0.96 & 10.23 & 9.52 & 10.40 & 2,525 \\
        & 500 & 1.05 & 0.96 & 0.98 & 11.06 & 9.61 & 11.54 & 3,147 \\
        & 600 & 1.07 & 0.97 & 0.94 & 10.92 & 9.78 & 13.33 & 3,772 \\
        & 700 & 1.09 & 0.94 & 0.97 & 10.38 & 9.22 & 14.12 & 4,393 \\
        \midrule

        \multirow{7}{*}{\shortstack{Medium\\(336,521)}}
        & 100 & 1.73 & 2.17 & 1.98 & 19.06 & 17.79 & 15.84 & 1,345 \\
        & 200 & 2.00 & 2.12 & 1.99 & 19.27 & 17.68 & 17.18 & 2,627 \\
        & 300 & 2.19 & 2.15 & 1.96 & 18.64 & 18.72 & 18.49 & 3,904 \\
        & 400 & 2.25 & 2.12 & 2.03 & 19.40 & 18.13 & 19.74 & 5,182 \\
        & 500 & 2.31 & 2.02 & 1.90 & 20.67 & 18.11 & 21.99 & 6,462 \\
        & 600 & 1.80 & 2.02 & 2.04 & 20.30 & 18.53 & 25.29 & 7,742 \\
        & 700 & 2.31 & 1.95 & 1.96 & 19.68 & 17.38 & 26.92 & 9,019 \\
        \midrule

        \multirow{7}{*}{\shortstack{Large\\(427,778)}}
        & 100 & 2.29 & 2.83 & 2.59 & 27.96 & 26.15 & 23.32 & 1,707 \\
        & 200 & 2.50 & 2.86 & 2.56 & 28.15 & 25.98 & 25.19 & 3,335 \\
        & 300 & 2.69 & 2.66 & 2.56 & 27.25 & 27.51 & 27.11 & 4,959 \\
        & 400 & 2.89 & 2.58 & 2.66 & 28.47 & 26.21 & 29.18 & 6,584 \\
        & 500 & 2.98 & 2.64 & 2.61 & 30.19 & 26.76 & 32.39 & 8,211 \\
        & 600 & 2.98 & 2.35 & 2.61 & 29.81 & 27.24 & 37.13 & 9,839 \\
        & 700 & 2.99 & 2.67 & 2.61 & 28.78 & 25.48 & 39.63 & 11,465 \\
        \bottomrule
    \end{tabular}%
    }
\end{table}

\begin{table}[t]
    \centering
    \caption{Ablation comparison of loss variants at $K=500$ and $K=700$ on the SUM test set. For each trained loss variant, clustering is repeated with five $k$-means++ seeds. Entries report the mean $\pm$ standard deviation across the five runs}
    \label{tab:loss_ablation}
    \resizebox{\columnwidth}{!}{%
    \begin{tabular}{lcccc}
        \toprule
        Config & \multicolumn{4}{c}{$K=500$} \\
        \cmidrule(lr){2-5}
        & ASA$\uparrow$ & EV$\uparrow$ & GR$\uparrow$ & Boundary F1$\uparrow$ \\
        \midrule
        $Loss$1 & $0.8656\pm0.0018$ & $0.7857\pm0.0032$ & $0.5370\pm0.0045$ & $0.4492\pm0.0027$ \\
        $Loss$2 & $0.8935\pm0.0044$ & $0.8092\pm0.0016$ & $0.5576\pm0.0029$ & $0.4766\pm0.0038$ \\
        $Loss$3 & $0.9004\pm0.0021$ & $0.8104\pm0.0047$ & $0.5568\pm0.0014$ & $0.4710\pm0.0035$ \\
        $Loss$4 & $\mathbf{0.9217}\pm0.0022$ & $\mathbf{0.8390}\pm0.0028$ & $\mathbf{0.5870}\pm0.0039$ & $\mathbf{0.5134}\pm0.0048$ \\
        \midrule
        Config & \multicolumn{4}{c}{$K=700$} \\
        \cmidrule(lr){2-5}
        & ASA$\uparrow$ & EV$\uparrow$ & GR$\uparrow$ & Boundary F1$\uparrow$ \\
        \midrule
        $Loss$1 & $0.8741\pm0.0036$ & $0.8051\pm0.0024$ & $0.5302\pm0.0019$ & $0.4373\pm0.0041$ \\
        $Loss$2 & $0.9038\pm0.0012$ & $0.8329\pm0.0043$ & $0.5552\pm0.0037$ & $0.4684\pm0.0028$ \\
        $Loss$3 & $0.9095\pm0.0048$ & $0.8391\pm0.0015$ & $0.5551\pm0.0026$ & $0.4617\pm0.0039$ \\
        $Loss$4 & $\mathbf{0.9316}\pm0.0015$ & $\mathbf{0.8594}\pm0.0019$ & $\mathbf{0.5868}\pm0.0033$ & $\mathbf{0.5006}\pm0.0040$ \\
        \bottomrule
    \end{tabular}%
    }
\end{table}

\begin{table}[t]
    \centering
    \caption{Connectivity statistics at $K=500$, averaged over the 12 SUM test scenes and five $k$-means++ initialization seeds with fixed network parameters. Count-based statistics are rounded to the nearest integer}
    \label{tab:connectivity_ablation}
    \scriptsize
    \setlength{\tabcolsep}{3pt}
    \begin{tabular}{@{}lcc@{}}
        \toprule
        Statistic & Enforcement off & Enforcement on \\
        \midrule
        Connected components per scene & 3550 & 509 \\
        Mean components per supervoxel & 7 & 1 \\
        Disconnected supervoxels per scene & 441 & 8 \\
        Maximum components per supervoxel & 42 & 3 \\
        Connected supervoxels (\%) & 11.77 & 98.49 \\
        \bottomrule
    \end{tabular}
\end{table}

\begin{figure}[t]
    \centering
    \includegraphics[width=\linewidth, alt={Comparison of supervoxel partitions before and after connectivity enforcement, showing the removal of most disconnected fragments.}]{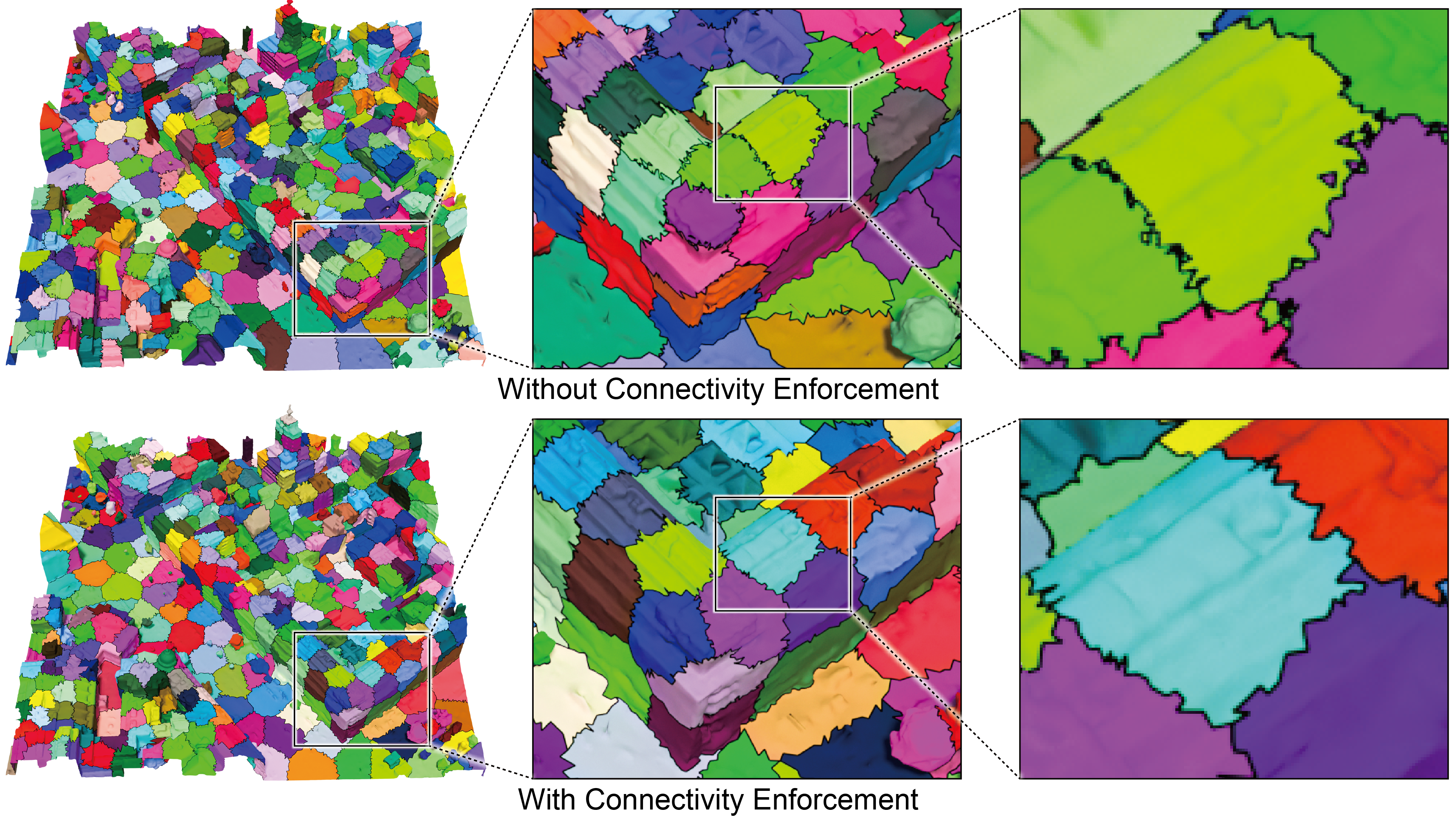}
    \caption{Effect of connectivity enforcement. Applying the enforcement step after hard assignment removes most isolated components and substantially increases the proportion of single-component supervoxels.}
    \label{fig:enforce}
\end{figure}

\begin{figure*}[t]
    \centering
    \includegraphics[width=\linewidth, alt={Qualitative loss ablation showing the input mesh, semantic ground truth, and partitions produced by Loss1 through Loss4.}]{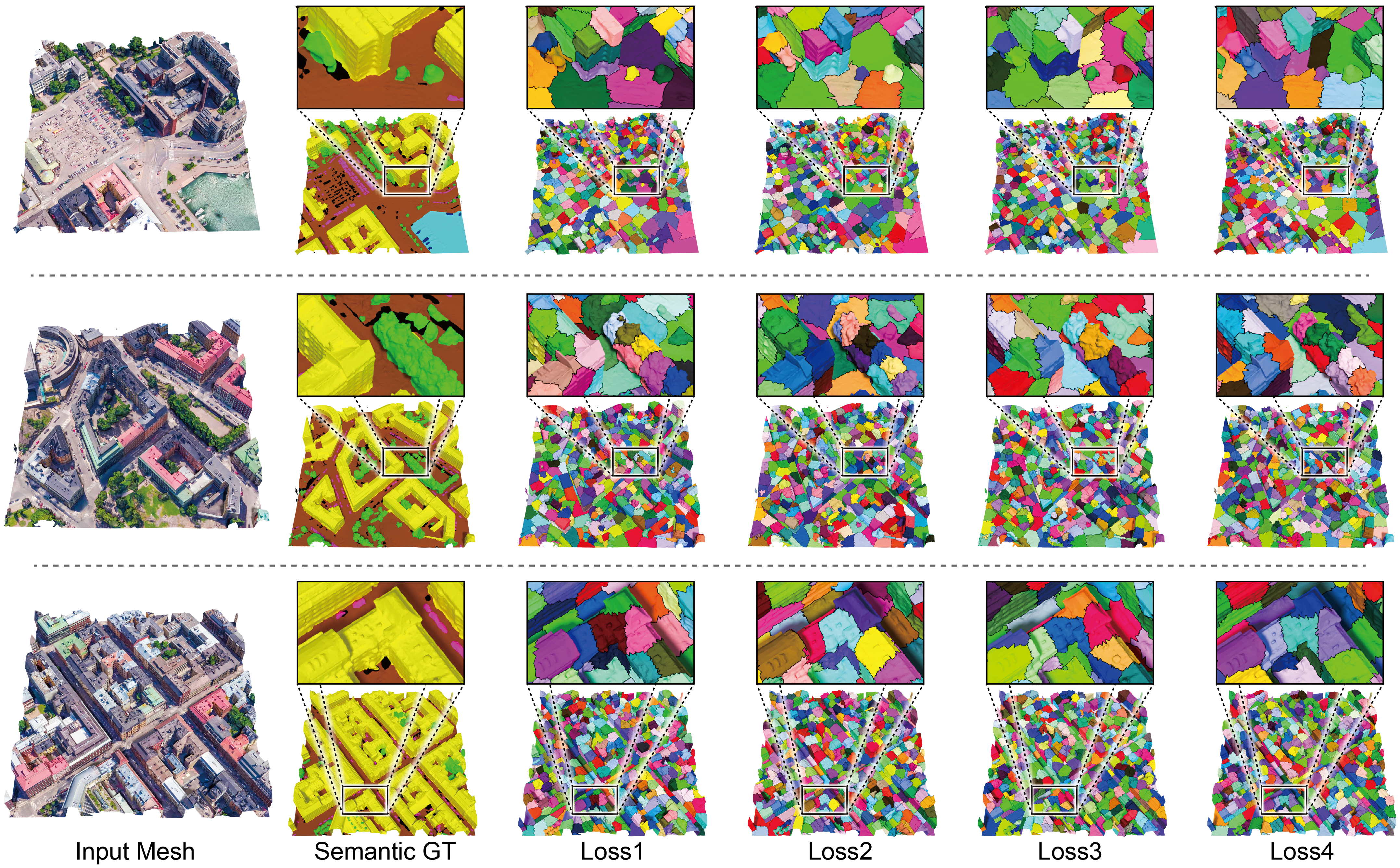}
    \caption{Qualitative loss ablation at $K=500$. From left to right: input mesh, semantic ground truth, and the supervoxel partitions produced by $Loss$1--$Loss$4. The semantic ground truth is included as a reference for locating semantic boundaries; colors in the predicted partitions distinguish individual supervoxels and do not encode semantic classes. Zoomed regions highlight differences in boundary alignment and local partition coherence, with the complete objective ($Loss$4) providing the best overall balance.}
    \label{fig:loss_ablation}
\end{figure*}

\subsection{Ablation Study}

\textbf{Training objective.} All four variants use the same connectivity refinement. $Loss$1 favors compact regions of one semantic class, so it can group nearby faces on opposite slopes of a roof. $Loss$2 adds adjacency smoothness to this baseline. $Loss$3 jointly adds normal and curvature regularization to the baseline, penalizing deviations from the region representatives. $Loss$4 combines the adjacency and surface terms.

\textbf{Effect on region formation.} At both budgets, $Loss$2 gives higher mean Boundary F1 than $Loss$3, while $Loss$3 gives higher mean ASA and EV (Table~\ref{tab:loss_ablation}). The adjacency term penalizes differences in the soft assignments of faces sharing an edge. The surface terms compare each face with its region representative, so a change in orientation can guide a split within one semantic class. The close-ups at $K=500$ in Fig.~\ref{fig:loss_ablation} show where the four variants place boundaries on the same surfaces. Combining both constraints yields the highest mean scores on all four metrics.

\textbf{Connectivity after hard assignment.} Small differences between nearly tied probabilities can switch a face's winning label and leave separate patches with the same label. In each hard partition, the largest component of each region keeps its label. Detached fragments join the neighboring region with which they share the most edges (Fig.~\ref{fig:enforce}). This reduces the mean number of disconnected supervoxels per scene from 441 to 8 (Table~\ref{tab:connectivity_ablation}). Those residual fragments are obscured when the mean component count is rounded to one.

\subsection{Limitations}
\label{sec:limitations}

\begin{figure}[t]
    \includegraphics[
        width=\linewidth,
        alt={Failure case showing an input urban mesh, semantic ground truth with small vehicles on the ground, and the proposed supervoxel partition in which some vehicle-ground boundaries are not fully preserved.}
    ]{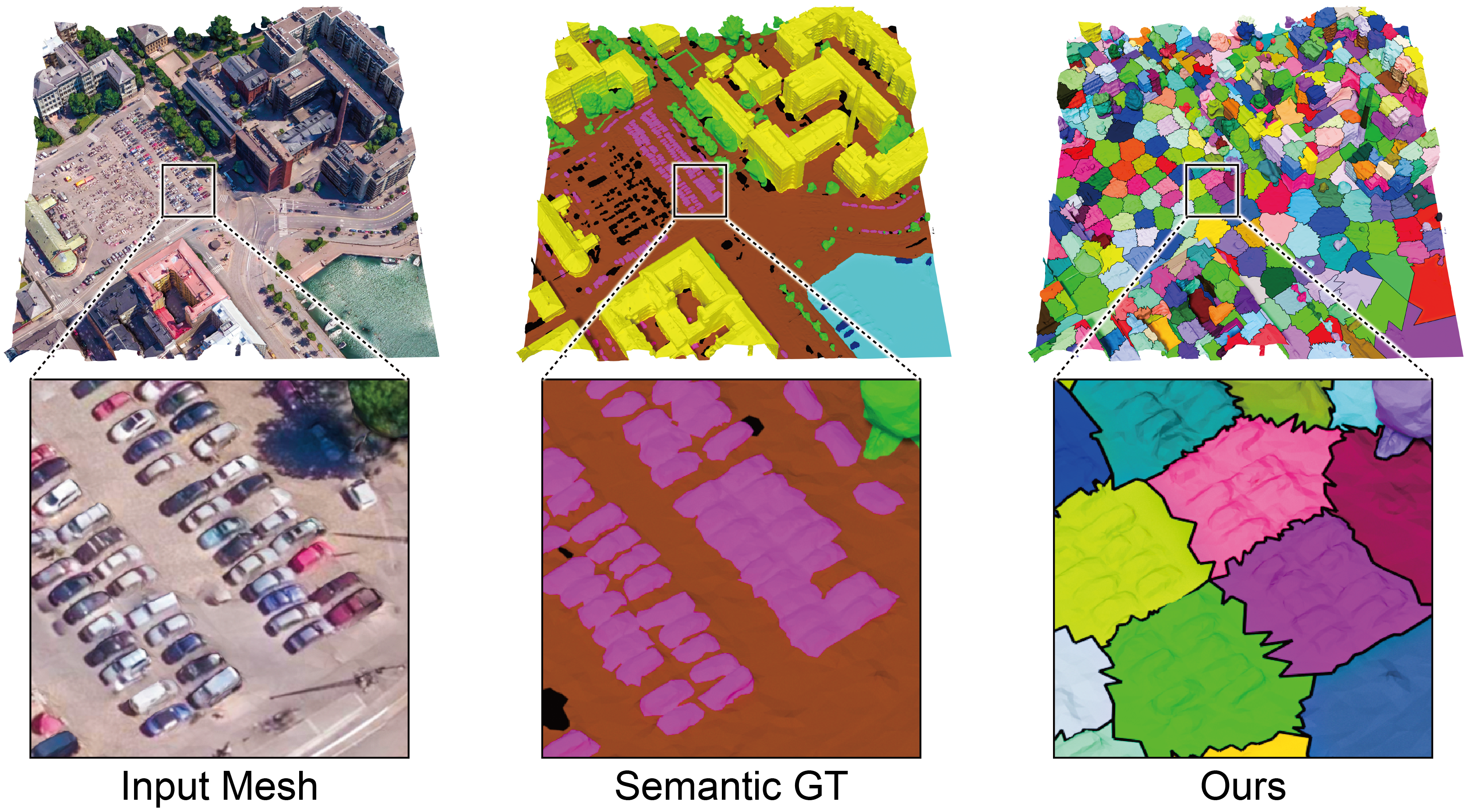}
    \caption{Representative failure case on the SUM test set. From left to right: input mesh, semantic ground truth, and predicted supervoxels. The semantic ground truth indicates vehicle--ground boundaries, while some predicted supervoxels cross these small-object boundaries.}
    \label{fig:failure_case}
\end{figure}

Despite the overall improvements, the proposed method remains less reliable for small objects, thin structures, or rare semantic classes represented by relatively few mesh faces. Fig.~\ref{fig:failure_case} shows a representative example in which several vehicles lie on a much larger ground surface. The semantic ground truth indicates clear vehicle--ground interfaces, whereas the predicted partition does not preserve all of these boundaries: some supervoxels extend across individual vehicles and their surrounding ground. Such failures can arise when an object has a small spatial footprint, weak local geometric contrast, or reconstruction artifacts that smooth the transition between neighboring surfaces. In Fig.~\ref{fig:failure_case}, these errors are concentrated around the small vehicle boundaries, while the larger surrounding surfaces remain comparatively coherent.

Under a prescribed $K$, large surfaces and small objects compete for a limited number of regions. Noisy normals, irregular tessellation, and sparse face support can further weaken the geometric cues used by the clustering distance and surface regularizers, preventing small or thin structures from receiving separate boundaries. Adaptive budget allocation based on local geometric complexity may improve these cases.

\rev{While our evaluations across the SUM and Wuhan benchmarks as well as the downstream classification task demonstrate effectiveness on both datasets and practical utility on urban meshes, extending the framework to broader 3D domains and end-to-end downstream training remains an important direction for future work. In addition, GPU memory consumption increases with the target budget $K$ because differentiable clustering maintains dense face-to-cluster assignments.}
\section{Conclusion}
\label{sec:conclusion}

We presented a mesh-native supervoxel clustering framework for large-scale urban meshes. Under a fixed region budget, each iteration assigns faces using learned features, positions, and surface normals, then updates the region representatives from those soft assignments. A face near a crease can thus favor the region that follows its surface orientation even when both centers are nearby. Mesh adjacency guides feature learning and encourages neighboring faces to agree during training. After discretization, the same mesh edges identify detached fragments for local reassignment.

\rev{Experiments on SUM and Wuhan show that our method achieves the highest ASA, GR, and Boundary F1 across all evaluated target budgets, alongside competitive or superior EV. Moreover, pooling predictions from a fixed face classifier within our learned supervoxels yields the highest mIoU and overall accuracy on both urban datasets.}

\rev{More broadly, this work is grounded in the view that effective urban mesh partitioning requires tightly aligning learned semantics with explicit surface geometry and native mesh connectivity. Combining geometry-aware iterative clustering with dual-stage adjacency handling effectively balances semantic fidelity, boundary adherence, and structural regularity for downstream urban 3D scene analysis.}

\section*{Acknowledgments}
This work was supported in part by National Key Research and Development Program of China (2024YFB3908500, 2024YFB3908502), NSFC (U26D9039, 62402322), Shenzhen Science and Technology Program (KJZD20240903100022028, KQTD20210811090044003), and Guangdong Provincial Key Laboratory of Visual Media and Multidimensional Intelligence (2026B1212010012).

\bibliographystyle{IEEEtran}
\bibliography{SupervoxelClustering}

\begin{IEEEbiography}
[{\includegraphics[
  width=1in,
  height=1.25in,
  clip,
  keepaspectratio
]{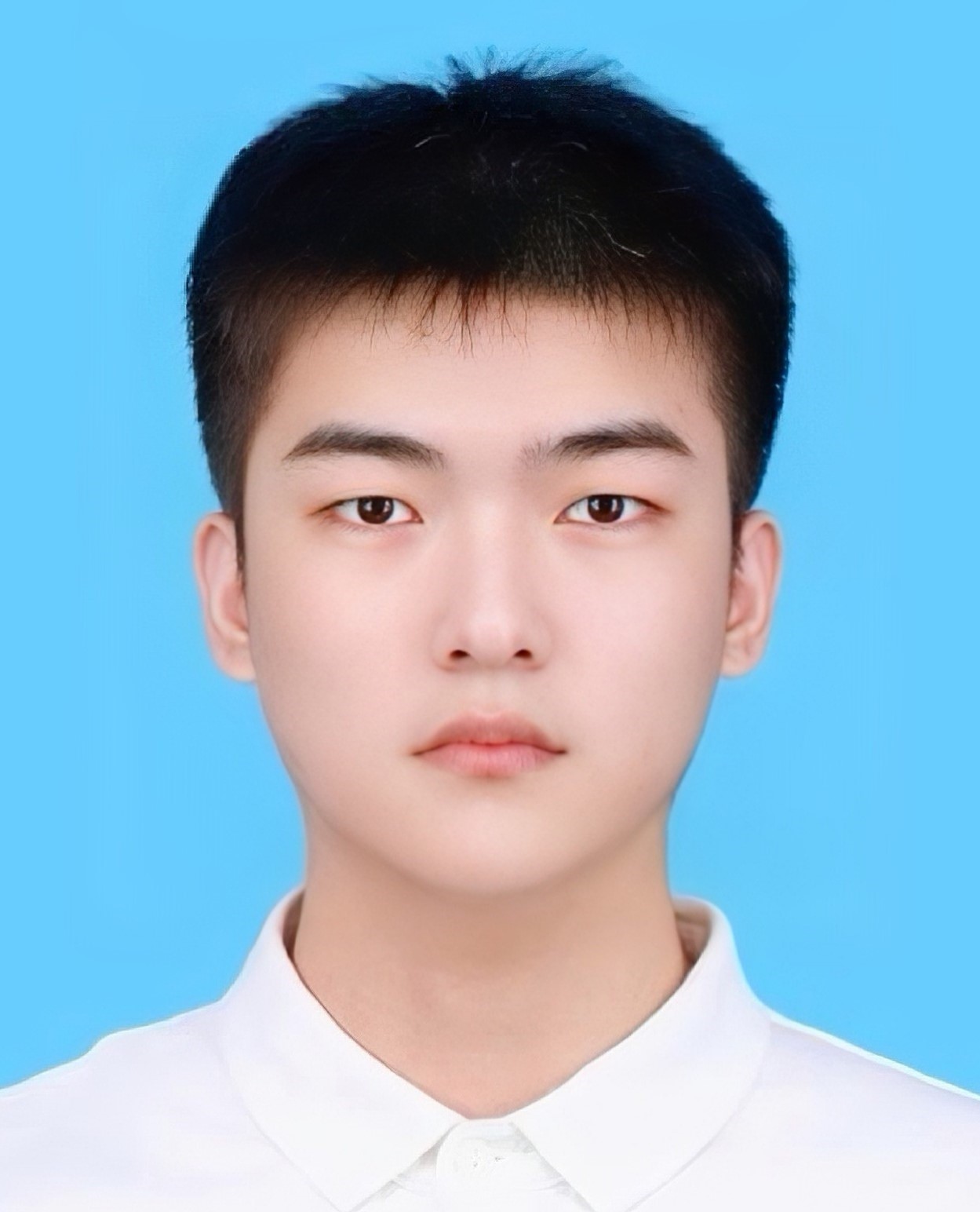}}]
{Qiaoyu Zhu} received the B.Sc. degree in information and computing science and the B.Eng. (minor) degree in computer science from Shenzhen University, China, in 2026. He is currently a Ph.D. student in computer science with the Visual Computing Research Center (VCC), College of Computer Science and Software Engineering, Shenzhen University, China. His research interests primarily focus on computer graphics.

\end{IEEEbiography}

\begin{IEEEbiography}
[{\includegraphics[
  width=1in,
  height=1.25in,
  clip,
  keepaspectratio
]{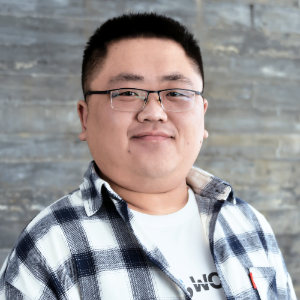}}]
{Guoqing Yang} received the B.E. degree from Lanzhou University, in 2013, and the Ph.D. degree in optical engineering from the University of Chinese Academy of Sciences, in 2018. He is currently an associate researcher with the College of Computer Science and Software Engineering, Shenzhen University, China. His research interests include point cloud processing and 3D scene understanding.

\end{IEEEbiography}

\begin{IEEEbiography}
[{\includegraphics[
  width=1in,
  height=1.25in,
  clip,
  keepaspectratio
]{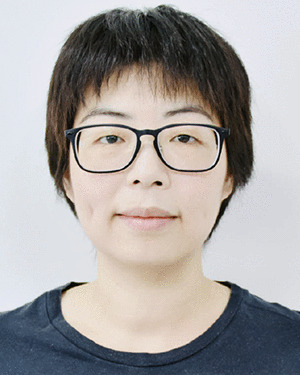}}]
{Hui Huang} is a Chair Professor at Shenzhen University, where she serves as Dean of the College of Computer Science and Software Engineering and Founding Director of the Visual Computing Research Center. Her research spans computer graphics and vision, with a focus on geometry. She has served on the editorial boards of ACM TOG and IEEE TVCG, and is an ACM SIGGRAPH Academy inductee and IEEE Fellow. She has also been appointed Technical Papers Chair for ACM SIGGRAPH Asia 2027. 
\end{IEEEbiography}

\end{document}